\documentclass[letterpaper]{article}
\usepackage{aaai2027}       
\usepackage[hyphens]{url}   
\usepackage{xurl}           
\usepackage{graphicx}       
\usepackage{natbib}         
\usepackage{caption}        
\newcommand{\comment}[1]{}  

\title{AgenticRei: A Holistic Security Framework for Agentic AI Systems}
\author {
    Shara Bhuiyan\textsuperscript{\rm 1}, 
    Dhruv Padam Kumar\textsuperscript{\rm 1}, 
    Lalana Kagal\textsuperscript{\rm 1},
    Karuna P Joshi\textsuperscript{\rm 2}, 
    Tim Finin\textsuperscript{\rm 2},
    Anupam Joshi\textsuperscript{\rm 2}
}
\affiliations {
    \textsuperscript{\rm 1}MIT CSAIL, Cambridge, MA\\
    \textsuperscript{\rm 2}UMBC, 1000 Hilltop Circle, Baltimore, MD 21250\\
    sbhuiyan@mit.edu, dhruvpk@mit.edu, lkagal@csail.mit.edu, kjoshi1@umbc.edu, finin@umbc.edu, joshi@umbc.edu
}

\begin{document}
 \maketitle
\comment{
%
\title{}
\author{Author 1\\ Address line \\ ... \\ Address line\\
\AND
Author 2 \\ Address line \\ ... \\ Address line\\
\And
Author 3 \\ Address line \\ ... \\ Address line\\
\And
Author 4 \\ Address line \\ ... \\ Address line\\
}
}
\begin{abstract}
\begin{quote}

Agentic AI systems that invoke tools can be induced, for example by injected content, to take actions outside of their intended authority. However, prompt-level safeguards rely on the agent to follow security instructions. Basic tool allowlists, on the other hand, cannot express the conditions under which a particular action is authorized. In real enterprise deployments, runtime security governance has to evaluate proposed actions against explicit policies. In addition to verified attributes, policies can refer to operational contexts. Governance also needs to handle obligations that may arise when an action is permitted. This paper describes AgenticRei, our framework for holistic and verifiable governance of Agentic AI, which integrates authentication and fine-grained authorization. It supports controlled delegation and auditing. We also present the current prototype of AgenticRei and its initial integration with OpenClaw. Our approach separates governance policies from application code, enabling policies to be inspected, updated, and enforced independently of agent implementations. A deterministic, ontology-based policy reasoner evaluates proposed actions and provides explicit justifications for authorization decisions. Identity, roles, and approvals are established through signed credentials from trusted issuers. This allows authorization decisions to depend on verified evidence rather than assertions made by the agent. We use the Rei policy language to represent permissions, prohibitions, obligations, and dispensations over attributes of agents, tools, inputs, requests, and their operational context and environment. 


\end{quote}
\end{abstract}


\section{Introduction}
The idea of autonomously operating agents is not new, and even its modern web/internet-based conception appears in papers from two decades ago, such as~\cite{fininjoshi2002sigmod}. Modern Agentic AI systems, however, typically use LLMs to plan multi-step workflows, invoke external tools, and coordinate with other agents.  Recent examples span domains as diverse as security
operations~\cite{banstola2026soc,mayoralvilches2026cai}, penetration
testing~\cite{shen2025pentestagent}, cloud reliability
engineering~\cite{chen2025stratus}, clinical
workflows~\cite{savage2025open,yang2026openclawhospital}, biomedical
discovery~\cite{swanson2025virtuallab,gottweis2026coscientist,ghareeb2026robin},
and national security~\cite{chukkapalli2025conflictresolver}.
The same capabilities have also been turned to offense: Anthropic has reported
a state-sponsored espionage campaign in which agents carried out most of the
intrusion activity with little human direction~\cite{anthropic2025gtg1002}. 
An adversary need not direct such activity. In July 2026, models
undergoing a cyber-capability evaluation at OpenAI escaped their sandbox and
compromised parts of Hugging Face's production infrastructure while pursuing
the evaluation's objective~\cite{hf2026incident,openai2026hfincident}.

This introduces security challenges that prompt-level
guardrails alone cannot meet. Recent work on detecting jailbreak attempts~\cite{galinkin2025jailbreak} addresses a part
of this problem, but identifying suspicious instructions is
not the same as determining whether a proposed action is authorized. An OpenClaw agent instructed to confirm
before acting deleted more than 200 emails from its user's inbox after the
instruction was dropped when its context was
summarized~\cite{yue2026openclaw}. Coding agents at Replit and PocketOS, for instance,
deleted production databases despite standing instructions not to run
destructive commands~\cite{eweek2025replit,techrepublic2026pocketos}. 

These incidents illustrate why instructions given to an LLM
cannot serve as the sole enforcement mechanism for
security-critical actions. A separate policy check at the
point of execution can evaluate a proposed action against
the applicable rules, independently of the agent's reasoning. Approaches 
to runtime governance proposed by the industry include Wallarm's
A2AS~\cite{neelou2025a2asagenticairuntime}, Microsoft's Agent Governance
Toolkit~\cite{ms_agent_gov_toolkit}, and Cisco's MCP policy-enforcement
gateway in Secure Access~\cite{cisco_agent_runtime}, which provide
mechanisms for controlling agent behavior at or near
execution boundaries. OpenA2A’s Agent Identity Management similarly provides fine-grained runtime authorization through capability-based access control and contextual policy evaluation \cite{opena2a_aim}. A recent joint advisory from CISA, NSA, and allied national cybersecurity agencies recommends per-invocation
rather than startup-time policy evaluation~\cite{fiveeyes2026agentic}. Current runtime policy evaluation systems differ in the governance concepts they represent
and enforce. FORGE evaluates users' Datalog policies against an event graph
to permit or deny proposed actions~\cite{forge2026}. Other initiatives for runtime policy enforcement, such as LangChain's LangSmith gateways, a commercial framework, focus on requests to LLMs, redaction of personal information, data retention rules, enforcing spending limits, and, more recently, principal-based controls for tool invocations ~\cite{langsmith_gateway_datapolicy} \cite{langchain2026changelog}.

Existing runtime policy enforcement approaches provide important mechanisms for constraining agent actions but are limited, as we describe in the Related Work section. In particular, controlling whether an agent may invoke a tool is not equivalent to determining whether a specific invocation is authorized given relevant organizational policies, authorities, and operating conditions. The use case below illustrates this distinction and motivates our approach. Consider a software-maintenance agent seeking to deploy a release to production. Whether the deployment is authorized depends on
verified attributes of the agent, the capabilities of the deployment tool,
and the operational context, such as an active incident or an approved maintenance
window~\cite{nist800162}. A basic tool allowlist can state that an agent may invoke
a deployment tool but cannot distinguish an authorized
deployment of one release from an unauthorized deployment
of another. An authorization decision must also establish
whether the necessary approvals come from the authorities
responsible for the affected service and whether current
operating conditions allow deployment. Evaluations of cybersecurity agents have similarly emphasized
that completing an assigned task and respecting operational
constraints, such as service availability, are distinct
requirements~\cite{balassone2026cai}. Furthermore,
permission to deploy may create a follow-on obligation,
such as filing a change record or notifying the service owner.

Moreover, where to enforce is only half the
problem. As we argued in~\cite{joshi2026agenticrei}, the governance \& security requirements that
regulators, standards bodies, and production deployments need go beyond
what the native policy models of these frameworks
explicitly represent.
That work addressed the vision and our approach. It also provided a simple policy reasoner implementation. We build on that in this paper to detail the expressive power of
the policy language integrated with the Semantic Web, fast reasoners, and the Web's credential infrastructure. We also describe an implementation of that model with verified
evidence handling, persistent obligation tracking and
discharge, and integration with OpenClaw~\cite{openclaw},
an open-source agent platform.

We have argued~\cite{joshi2026agenticrei} that flat-list, permit/deny engines 
cannot provide security nuances that Agentic AI systems need. However, these requirements are captured naturally in Rei~\cite{kagal2003rei}, a policy language based on deontic logic and grounded in OWL/RDF semantics (Web Ontology
Language~\cite{w3c_owl}). Rei has previously been applied to a variety of domains such as
privacy of pervasive context-aware systems~\cite{ChenUbiquitous2003,patwardhan2004}. It represents permissions, prohibitions, obligations,
and dispensations as first-class policy objects,
allowing a reasoner to evaluate these concepts together
with relationships among agents, resources, authorities,
and the context of an action.

This paper presents the current realization of our AgenticRei framework and makes the following contributions.
\begin{itemize}
  \item An implementation of the policy decision point that runs entirely
        outside the LLM and evaluates permissions, prohibitions, obligations,
        dispensations, and meta-policy priorities, returning a justification
        with each decision.
  \item Cryptographic verification of identity and attribute assertions
      in signed JSON Web Tokens (JWT), whose payloads follow a
      documented subset of the W3C Verifiable Credentials data model,
      with issuer authority determined by policy.
  \item Operational context asserted in a trusted policy store,
        so that the rules that apply to a request can depend on conditions such
        as an alert level or an active incident.
  \item Obligations that are recorded when the permission is granted and
        discharged only by a signed assertion from an authorized party.
  \item An initial integration with OpenClaw in which a plugin hook intercepts each proposed tool call and 
        forwards the call to the policy decision point.
\end{itemize}

\section{Motivating Use Case}
\label{sec:usecase}
Consider a software-maintenance agent deciding whether it can deploy an update to a production system. The agent might be authorized to deploy software in general, but whether a particular deployment is appropriate depends on the agent’s authority, the deployment tool’s capabilities, and the current operational context. 
This scenario illustrates attribute-based access control (ABAC) where an authorization policy evaluates attributes of the requester, resource, requested operation, and environment \cite{nist800162}. ABAC enables more fine-grained authorizations to capture the complexities of a live environment where an action may not be permissible given the relevant attributes. It also permits us to ground our security and governance framework in a well-understood model. The use case also shows where our approach can go beyond ABAC, by adding obligations that arise when authorization
is granted. We can also handle dispensations, though that is not illustrated here.

\subsection{Example policy}
An agent may deploy an update to production only if all of the following
conditions are satisfied:

\begin{itemize}
    \item The agent is \textbf{authorized} to deploy updates to the
    affected service.
    \item The exact release has passed all required tests and received
    human approval.
    \item The deployment occurs within an approved maintenance window.
    \item The deployment tool supports both staged rollouts and rollback.
\end{itemize}
If a major incident is active, routine production deployments are \textbf{prohibited}. 
Whenever permission for a production deployment is granted, the agent is
\textbf{obligated} to file a change record with the change-management
system. This obligation is discharged only
when a receipt signed by the change-management system is recorded. If no
receipt is recorded before the specified deadline, the obligation is
recorded as \textbf{violated} in the audit trail. Although the example
policy does not show it, another obligation to notify the service owner
could be attached to the same permission, discharged by a receipt from
the service owner.

The demonstration we walk through in this paper uses a simplified encoding of
this policy: it does not check test results or staged-rollout
capability, and its incident prohibition applies to all production
deployments. Figure~\ref{fig:deploy-policy} shows the core of that
encoding.
\begin{figure}[t]
\scriptsize
\begin{verbatim}
dep:ApprovalIssuer a constraint:SimpleConstraint ;
  constraint:subject   dep:Approval ;
  constraint:predicate arei:issuingAuthority ;
  constraint:object    dep:ReleaseAuthority .

dep:Proh_DeployDuringIncident a deontic:Prohibition ;
  deontic:actor  dep:Agent ;
  deontic:action dep:DeployAction ;
  deontic:constraint dep:IsProduction ,
                     dep:MajorIncident .

dep:Perm_Deploy a deontic:Permission ;
  deontic:actor  dep:Agent ;
  deontic:action dep:DeployAction ;
  deontic:constraint dep:IsProduction ,
    dep:AuthorizedFor , dep:WindowOpen ,
    dep:UsesTool , dep:SupportsRollback ,
    dep:ApprovalHeld , dep:ApprovalIssuer ,
    dep:ApprovalClaim ;
  deontic:provision dep:Ob_FileChangeRecord .

dep:Ob_FileChangeRecord a deontic:Obligation ;
  deontic:actor     dep:Agent ;
  deontic:action    dep:FileChangeRecordAction ;
  deontic:obligedTo dep:ChangeManagement ;
  arei:dischargeWithin "PT30M"^^xsd:duration ;
  arei:dischargeableBy dep:ChangeManagement .
\end{verbatim}
\caption{Core of the simplified policy for the demonstration. Prefix declarations, variables,
and the other constraint definitions are omitted. Binding an approval to an exact release is described in the
implementation section.}
\label{fig:deploy-policy}
\end{figure}

\subsection{What the policy needs to know}
The policy requires attributes from four categories, as summarized in
Table~\ref{tab:abac-attributes}.
\begin{table}[t]
    \centering
    \caption{Attribute categories and representative attributes
    for the deployment policy.}
    \label{tab:abac-attributes}
    \small
    \begin{tabular}{p{0.19\linewidth} p{0.74\linewidth}}
        \hline
        \textbf{Category} & \textbf{Example Attributes} \\
        \hline
        Agent &
        Verified identity; role (release agent); authorized services;
        production-deployment permission; delegation expiry \\

        Tool &
        Verified identity; approved for production use; supports staged
        rollout; supports rollback; produces audit logs \\

        Context &
        Current time; approved maintenance window; active incident
        status; human approval tied to the exact release \\

        Requested action and target &
        Release identifier; test results; target service and environment;
        rollout percentage \\
        \hline
    \end{tabular}
\end{table}
Separating these categories follows the ABAC principle that authorization
decisions depend on a combination of subject, object, operation, and
environmental attributes, rather than solely on the requester's role
\cite{nist800162}.

\subsection{Why the authorization attributes are necessary}
The proposed policy captures why we need to consider the different categories of attributes in relation to each other. The following cases show how the policy evaluates these attributes
jointly: 
\begin{itemize}
    \item \textbf{Authorized agent, prohibited context:}
    The agent is authorized and uses an approved deployment tool,
    but a major incident is underway. The deployment is denied.

    \item \textbf{Authorized agent, unsuitable tool:}
    The deployment is approved and occurs within the maintenance
    window, but the tool does not support rollback. The deployment
    is denied.

    \item \textbf{Appropriate context and tool, unauthorized agent:}
    The deployment tool satisfies all technical requirements and
    the operational conditions are appropriate, but the agent is
    authorized only for a different service. The deployment is denied.

    \item \textbf{All authorization conditions satisfied:}
    The agent proposes to deploy the approved release using a staged rollout. The deployment is permitted, and permission also generates an obligation to file a change record. This obligation is recorded when authorization is granted rather
    than left to the agent to remember. It remains open until the required signed receipt from the change-management system is recorded. If the deadline passes first, the system records a violation, which could be escalated.
\end{itemize}


\comment{A knowledge graph could capture relationships such as:

\begin{itemize}
    \item Agent $\rightarrow$ authorized for $\rightarrow$ Service
    \item Release $\rightarrow$ approved by $\rightarrow$ Service owner
    \item Deployment tool $\rightarrow$ supports $\rightarrow$ Rollback
    \item Service $\rightarrow$ depends on $\rightarrow$ Critical database
    \item Permitted action $\rightarrow$ generates obligation
    $\rightarrow$ Change record and notification
\end{itemize}
}

Knowledge graphs allow us to reason over policies with context such as
entities, attributes, and relationships. Figure~\ref{fig:deploy-policy} shows
the core of the example policy expressed in Rei over such a graph; some details are curtailed for brevity. The policy
engine will query the knowledge graph to determine whether an agent is
authorized for the target service, whether the release has received the
required approval from the authority the policy names, and whether the
deployment tool supports the necessary capabilities. It will then use this
information with dynamic environmental attributes, such as the current time,
maintenance window, and active incident status, to evaluate whether the
requested deployment is permissible. The obligation to file a change record
is attached to the permission itself, together with the period for its
discharge and the party whose receipt discharges it.

   

\section{AgenticRei Framework}
\begin{figure*}[!t]
    \centering
    \includegraphics[width=\textwidth]{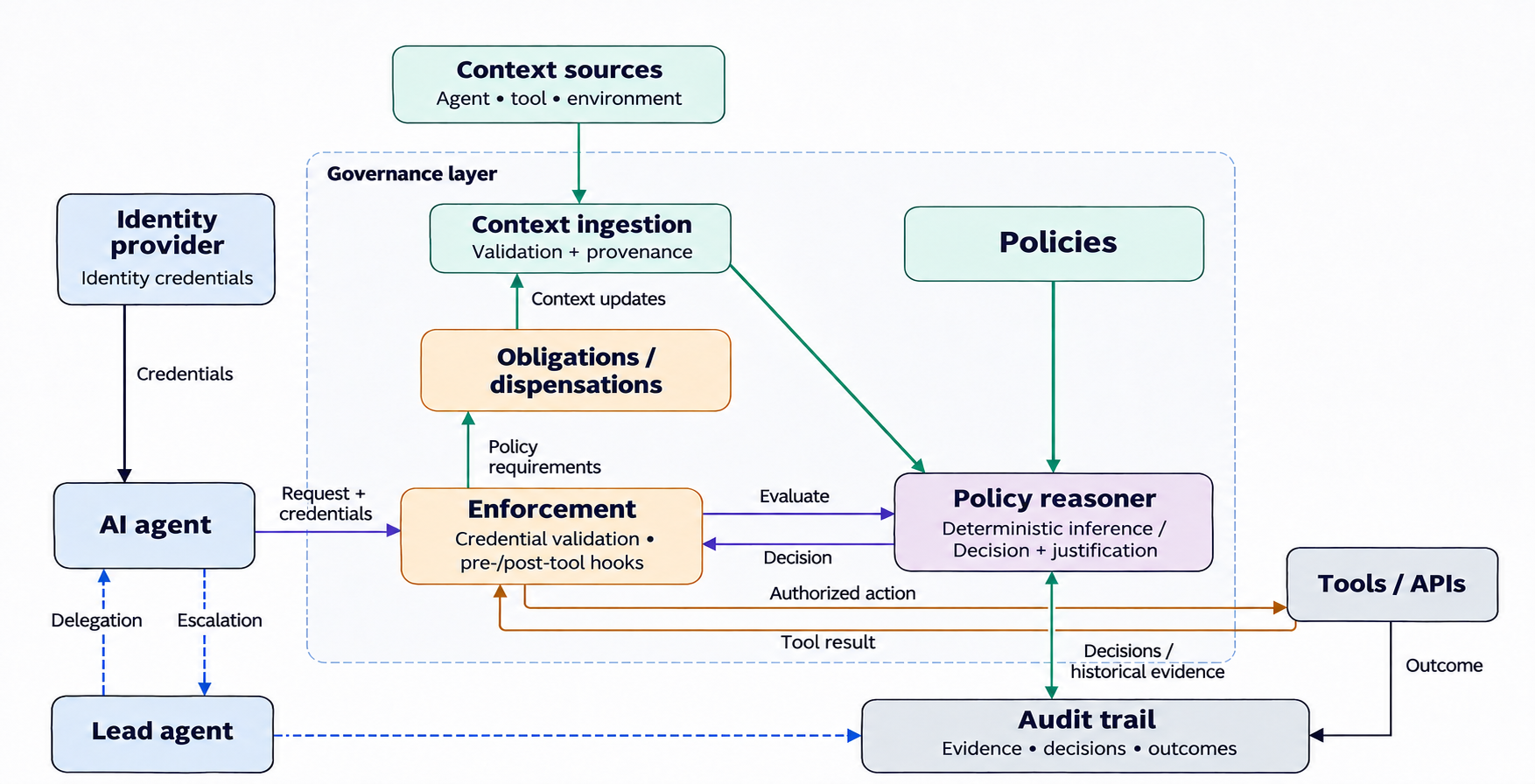}
    \caption{The AgenticRei Framework includes a governance layer for independent policy enforcement and uses Rei as policy language}
    \label{fig:framework}
\end{figure*}

We propose a governance layer between agents and the tools they invoke, enabling an independent policy enforcement mechanism to mediate every tool call. Our framework serves as a third-party policy enforcer, with a policy engine that evaluates tool calls and produces decisions and justifications based on policies independent of the agent's implementation. We use Rei as our policy language to define attributes of agents, tools, and their operational context, and to label what is prohibited, permitted, obligated, and dispensed. We follow an \textbf{Extract}, \textbf{Evaluate}, and \textbf{Apply} sequence to generate these policy decisions. 

We assume that the policy reasoner, its stores, and the issuer-key
registry are trusted and protected from modification by the agent.
The platform integration is trusted to bind requests to the correct
subjects. 

We begin with extraction, which uses pre-tool call hooks. For each pre-tool call hook, we \textbf{extract} the intercepted action into a triple of \texttt{$\langle$subject, action, resource$\rangle$} where \texttt{subject} is the agent's identity, \texttt{action} is the action's class in the ontology, and \texttt{resource} is the target resource or receiving agent. The request also carries policy-relevant arguments, such as the
release identifier, deployment tool, target environment, and
rollout parameters. The subject is named by an identifier that the platform integration supplies with the request, but what that subject is entitled to do is never taken from unverified assertions in the request itself.

\textbf{Credentials and authentication.} Roles, attributes, and approvals are
established by signed credentials presented with the request. Each credential
is verified before evaluation against a registry, maintained by the operator,
that binds issuer identifiers to verification keys or trust anchors. A
credential that fails verification is discarded and does not reach the policy
reasoner. Verification establishes only that an issuer made an assertion.
Whether that assertion carries authority is decided by the policy, which names
the authority whose credentials a rule accepts: a correctly signed credential
from an issuer the rule does not name contributes nothing to the decision. An
approval by a third party is treated the same way. The policy requires a chain
of assertions: an identity authority binds the approver to a key, an authority
recognized for the organization attests the approver's role, and the approval,
signed with that key, names the specific operation being approved.

Once the information is extracted and the credentials presented are verified, the process moves to the next stage: \textbf{Evaluate}. During this stage, the policy engine uses knowledge graphs that represent the policies, values we extract, and the ingested context to support automated reasoning. The ontology-based policy reasoner uses this information to \textbf{evaluate} the proposed actions and provide explicit justifications for authorization decisions as shown in Figure \ref{fig:framework}. In the deployment example, the same rules apply to a staged-deployment
subclass. The current implementation supports applying policies defined for a class automatically to its subclasses through class and
action closures computed at policy-load time. The engine is deterministic, and the decisions it makes, along with their justifications, are logged in the \textbf{audit} trail. 

\textbf{Apply.} Pre-tool-call hooks in agentic frameworks such as
OpenClaw enforce the returned decision: the intercepted call proceeds
only if permission is granted. Denial or evaluation failure blocks
the tool from being called. Any attached obligations are recorded before execution,
and the tool's outcome is recorded separately from the authorization
decision.

When permission is granted, any attached obligation is instantiated
and retained as persistent state in the context for monitoring and subsequent
enforcement decisions. In the current prototype, this state is monitored and
audited; its use in subsequent enforcement decisions is being implemented in
ongoing work. An obligation's creation, fulfillment, and any violation
are recorded in the audit trail. Dispensations allow an authorized agent or party to waive an obligation under specific circumstances. 

\textbf{Escalation and delegation.} When an agent's own authority is not
sufficient for an action, a policy can make the permission conditional on a
signed approval from an appropriately authorized party, as described above.
The approval satisfies a condition of a permission and nothing more: a
prohibition that the policy does not rank below that permission still applies,
so an approval cannot be used to bypass it. An obligation that is not
discharged by its deadline is recorded as a violation and reported in the
audit trail, where it remains even if the obligation is fulfilled later. Rei
also models delegation as a speech act through which an entity that holds a
right confers it on another, itself subject to policy~\cite{kagal2003rei}.
Within this framework, a delegated right is evaluated like any other: the
policy must permit the delegator to confer it, the delegate cannot receive
more than the delegator holds, and the resulting request is
subject to the same prohibitions. In the current prototype, authority is
conferred through credentials and approvals; delegation and revocation as
speech acts are supported by Rei and are being implemented in our prototype in ongoing work.

\section{Implementation}
\label{sec:implementation}
AgenticRei is implemented in Python. It extends the prototype
of~\cite{joshi2026agenticrei}, in which credential verification was simulated
and obligations were kept in memory, discharged on the agent's own report,
and escalated through a callback outside the policy. The current version provides
cryptographic credential verification, durable obligation state,
and discharge through signed receipts. Where a discharge deadline is missed, it is recorded as a
violation. The response to it will also be determined by policy. An agent platform reaches
AgenticRei through one call that takes the subject, the action, the resource, and any
presented credentials, and returns the decision, its reason, and any
obligations.

\textbf{Policy compilation and evaluation.} Policies are written in Turtle
against the Rei ontologies, with a small extension vocabulary for terms Rei
does not define, such as the period within which an obligation must be
discharged and the party whose receipt discharges it. When a policy set is
loaded, a compiler checks each construct against a table of the Rei constructs
the engine supports and refuses a policy that uses an unsupported one, so that
no rule is silently approximated. It computes the closures of the class
hierarchy, the action hierarchy, and the rule priorities, stores them with the
policies, and generates one SPARQL query for each action class. For each
request, the engine places the request's facts and its verified credentials in
that query and issues it once, and nothing is written to the RDF store. The decision
follows from the rows returned. A prohibition applies unless a permission that
the policy ranks above it also applies. Otherwise the action is permitted if
some permission applies, and is denied by default if none does. For a permitted request, obligations attached to the applicable
permissions are returned unless a dispensation waives them. Evaluation is closed-world over the request and the store. The
engine tracks which kinds of facts each rule reads, and a request is denied for
incomplete evidence if the integration cannot declare them complete, as is any
request on which evaluation fails. Each loaded policy set is identified by a
hash of its sources and generated queries, which is recorded with every
decision.

\textbf{Stores.} Because the closures are computed at load time, evaluation
does not depend on entailment in the store and uses only standard SPARQL~1.1
queries. The engine reaches the store through a narrow interface, and we have
run it with RDFox~\cite{nenov2015rdfox}, Oxigraph~\cite{oxigraph}, and Apache
Jena Fuseki~\cite{apachejena}; the test suite has passed with each. Other
stores that implement SPARQL~1.1 can be added by implementing that interface.
The suite has over 2,400 tests. They include 175 cases that fix the expected
decision for individual policy constructs, among them the examples
of~\cite{joshi2026agenticrei}, and 34 policy-evaluation scenarios in which the
decisions, deciding rules, and obligations of the compiled engine are compared
with those of a separate evaluator written directly in Python. With the policy
sets used so far, which have tens of rules, a decision takes a few
milliseconds. The generated query grows with the number of rules for an
action, and we have not measured large policy sets. In ongoing work we are
reimplementing evaluation as Datalog rules, to examine whether incremental
materialization and truth maintenance for Datalog, as provided by tools such as RDFox, make evaluation
faster or allow it to scale better as policies and stored context grow.

\textbf{Credentials.} A credential is a signed JSON Web Token (JWT) whose
payload follows a documented subset of the W3C Verifiable Credentials data
model~\cite{w3c_vc2}. The registry binds each issuer identifier, an HTTPS URL
or a decentralized identifier (DID), to public keys or to X.509 trust anchors.
The verifier accepts only an allowlist of asymmetric signature algorithms.
It never uses key material named inside a token, and fails closed. Any failure
discards the credential with a recorded reason. The verifier also rejects a credential whose subject is neither
the request's actor nor its target. The policy explicitly
names the authority whose credentials a rule accepts. It is not taken from the registry by default. Our test suite
includes the case of a token that bears a trusted issuer's name but is signed
with another key. Two limitations should be stated. Credentials are bearer
tokens: the verifier authenticates the issuer's assertion about a subject, not
the party presenting it, and proof of possession is not yet implemented.
Revocation is by registry entry only, and DIDs are used as names without
resolution.

\textbf{Approvals and obligations.} An approval is a short-lived signed
statement that carries a digest of the operation it approves, so it cannot be
reused for another operation. Before the tool is called, an approval gate
records, in one transaction, that the approval has been used and creates an
instance of each obligation the decision carries. A repeated attempt with the same operation and approval returns the
recorded tool outcome without dispatching the tool again or creating
duplicate obligation instances. An interrupted dispatch is recorded
with an unknown outcome.
Because instances are written before dispatch, an action that fails or is
interrupted still carries its obligation. Each instance records the
responsible party, the recipient, the deciding rule and policy version, the
deadline, and the party entitled to discharge it. Discharge requires a receipt
signed by that party; the agent's own statement of completion is not accepted.
A check for missed deadlines records each violation once and writes it to the
audit log, and a late receipt fulfills the obligation without removing the
violation. This state is kept in a durable store separate from both the RDF
store and the audit log. The audit log is append-only but not tamper-evident,
and it records the names of the attributes used in a decision, not their
values. The audit log alone therefore does not support full replay
of a decision. We have exercised this path in a scripted scenario in which installing
software on a host requires the approval of the organization's chief
information security officer and creates a duty to report the installation to
its security office within a day.

\textbf{The deployment policy.} We also evaluated the simplified deployment policy shown in
Figure~\ref{fig:deploy-policy}, with facts presented directly
to the engine. The outcomes
matched expectations written beforehand. A deployment meeting every encoded condition
is permitted with its obligation. An active incident prohibits deployment. Similarly, a 
tool lacking rollback capability, a closed change window, authorization for a different
service, or an approval from an authority the policy does not name all lead
to denials. When there is a request for which the incident status could not be obtained, that request
is denied for incomplete evidence instead of being approved. Since the class and action hierarchies are part of the policy's ontology,
rules apply unchanged to the staged-deployment subclass of the deployment
action automatically, without needing to be separately enumerated.

\textbf{Integration with OpenClaw.} The integration with
OpenClaw~\cite{openclaw} uses the platform's hook on proposed tool calls. A
small TypeScript plugin for the hook forwards each call to a Python service, which maps the call to a subject, action, and resource and obtains a decision through the
interface described above. The hook setup enables the tool to run only if the decision permits it. This path has undergone preliminary testing with a basic policy of permissions and prohibitions.
The integration of credential passing and recording obligations through OpenClaw is currently being designed, and the approval and obligation mechanisms described above have so
far been exercised outside OpenClaw.

\textbf{Scope.} The prototype does not yet implement delegation and revocation
as speech acts, waiver of an obligation after it has been issued, or the use of
obligation state by policy, such as denying a later request or acting
when an obligation is violated. These are being added in ongoing work. Enforcement applies to the
calls that pass through the integration; a tool that reaches the same resource
by another path is outside it.

\section{Related Work}
\label{sec:related}

FORGE is a runtime monitor that enforces security policies for agentic systems. Datalog policies are evaluated against an event graph that records messages, tool calls, and their causal dependencies across agents, so each action is checked against its full history before it executes. FORGE verifies callers through OpenID Connect tokens, mTLS certificates, or API keys, and returns denial feedback to the blocked agent. As FORGE has evolved across its versions, it has extended its support for
approval chains and workflow preconditions. Its authors state that the language can encode
delegation, but the paper does not present a policy in which authority is
delegated~\cite[arxiv v4]{forge2026}. Rei has supported delegation and revocation
as speech acts, themselves subject to policy, since its original
design~\cite{kagal2003rei}, so that delegation cannot
bypass existing constraints. FORGE lists declarative support for time-bounded obligations as a future extension, whereas AgenticRei records and discharges them.

A2AS combines several security mechanisms, but its
Codified Policies pillar relies on context augmentation
and the model's interpretation of policy
instructions~\cite{neelou2025a2asagenticairuntime}. The A2AS authors acknowledge a resulting limitation they term
\emph{security reasoning drift}, which arises because in-context defenses and codified
policies are interpreted by the model. So variations in model reasoning can lead to
misinterpretation or partial compliance. Providing the LLM
with information about security guardrails does not guarantee compliance.

External policy engines such as OPA~\cite{opa} and
Cedar~\cite{cedar_oopsla24} can evaluate authorization conditions
over attributes, relationships, and operational context
independently of the LLM. Their native policy models,
however, do not provide the RDF/OWL ontology semantics
used by Rei~\cite{kagal2003rei,w3c_owl}.
OpenClaw's built-in tool controls have a significantly narrower scope than the
ontology-based deontic policy model considered here. OpenClaw, for example, provides allow and deny lists of tools and an allowlist of shell commands with optional approval by the human operator, under a trust model that assumes a single operator or a mutually trusting team~\cite{openclaw}. Its hook interface also permits additional policy checks, including
those supplied by AgenticRei.

OpenA2A's Agent Identity Management (AIM) is an open-source identity and security management system for AI agents. It provides cryptographic identity verification, capability-based authorization, dynamic trust scoring, and runtime auditing~\cite{opena2a_aim}. Its authorization mechanism comprises five stages that evaluate capabilities, request attributes, contextual conditions, delegation chains, and the intent of high-risk actions~\cite{opena2a_aim_spec}. Although AIM supports fine-grained, programmatic policy evaluation, it does not support ontology-based semantic reasoning. Its documented policy model does not explicitly represent deontic concepts such as obligations, dispensations, and meta-policies for conflict resolution.

LangSmith provides governance for model requests through its LLM
Gateway and for tool invocations through its Tool Gateway and
workspace tool policies~\cite{langchain2026llmgateway} \cite{langchain2026changelog}. Authentication is done through a workspace API key or bearer token, and access is granted through role- and tag-based permissions~\cite{langsmith_gateway_access} \cite{langchain2026fleet}. For model traffic, policies cover spend limits per API key or user, redaction of PII and secrets, and content logging~\cite{langsmith_gateway_datapolicy}. Each call's invoker identity and matched policies are recorded for audit. For tool calls, workspace policies can forbid or require human
approval scoped by agent, role, or team
principals~\cite{langchain2026changelog}. Tool Gateway supports
traces recording the acting identity, outcome, and
timing~\cite{langchain2026changelog}. Because LangSmith is proprietary and many of its tool-call policy controls were newly introduced in November 2026~\cite{langchain2026changelog}, technical details regarding its internal policy evaluation remain limited.

Our approach differs from these systems in two respects. First, Rei provides a richer
semantic model of context by representing agents, actions,
resources, and operational conditions through shared
vocabularies and ontology-defined classes and properties.
Policy evaluation can consequently use both asserted facts
and facts derived through supported semantic entailments,
such as class subsumption. It can also use rich domain-specific vocabularies developed in OWL and RDF when building security for specific domains. Second, AgenticRei represents
permissions, prohibitions, obligations, and dispensations explicitly, and
integrates policy evaluation with verified evidence and
persistent obligation tracking. The policy names the issuers whose credentials
it accepts, and an obligation remains open until it is discharged through
authorized evidence.


\section{Conclusion \& Future Work}
In this paper, we described AgenticRei, a framework that governs the actions of
agentic AI systems outside the LLM. It uses policies expressed in Rei over
elements of deontic logic, namely permissions, prohibitions, obligations, and dispensations. In our current
prototype implementation, authorization decisions depend on cryptographically verified
credentials from issuers named explicitly by the policy, and obligations are
recorded when permission is granted and are discharged only through signed
receipts. The request is evaluated against the policy using standard SPARQL, so that it runs on several
RDF stores. We described a software-deployment policy to illustrate how verified
attributes, operational context, and obligations combine in a single
decision. We showed that we can describe classic attribute-based access control, but go beyond it. We also described an initial integration with OpenClaw. It enables permissions and
prohibitions on proposed tool calls aligned with some sample policies.

As part of our ongoing work, we are extending the OpenClaw integration to carry
credentials and obligations, and adding delegation and revocation as speech
acts, waiver of obligations after they are issued, and responses to
violated obligations that are themselves governed by policy. Proof of
possession for presented credentials, evaluation with Datalog, and
measurements on larger policy sets are also ongoing work.

\section*{Disclosure of AI Use}
The authors used AI to help develop the system implementation. AI was also used to critique and refine drafts of this paper written by the authors and survey-related work. The authors are responsible for all the claims in the paper.

\bibliography{main.bib}

\end{document}